\documentclass[11pt,letterpaper]{article}
\usepackage[T1]{fontenc}
\usepackage{lmodern}
\usepackage[letterpaper,top=0.81in,bottom=0.85in,left=0.85in,right=0.85in]{geometry}
\usepackage{amsmath,amssymb,graphicx,booktabs,array,tabularx}
\usepackage{xcolor}
\usepackage{fancyhdr}
\usepackage[numbers,sort&compress]{natbib}
\usepackage[hidelinks]{hyperref}

\definecolor{ink}{HTML}{172A3C}
\definecolor{accent}{HTML}{115B77}
\hypersetup{colorlinks=true,linkcolor=accent,urlcolor=accent,citecolor=accent,
  pdftitle={RILLE: Contact-Qualified Simulation of 4,096 Lunar Rover Worlds at 20 Hz},
  pdfsubject={Lunar rover simulation, numerical contact, GPU benchmarking, and sensor replay}}
\newcolumntype{Y}{>{\raggedright\arraybackslash}X}

\title{\bfseries\textcolor{ink}{RILLE: Contact-Qualified Simulation}\\[0.26em]
\large of 4,096 Lunar Rover Worlds at 20 Hz}
\hypersetup{pdfauthor={Leonidas Askianakis, Siddarth Ramasubramanian, Aditya Abhijeet Kothari}}
\author{Leonidas Askianakis \quad Siddarth Ramasubramanian \quad Aditya Abhijeet Kothari\\[0.35em]
Stanford University\\[0.25em]
\small Correspondence: \href{mailto:leoask@stanford.edu}{\nolinkurl{leoask@stanford.edu}}}

\date{December 2026}

\begin{document}
\maketitle

\begin{abstract}
A GPU simulator can replay the same wrong rover trajectory bit for bit. On a lunar-gravity wheel--heightfield benchmark, a deterministic CUDA solver deviated from a double-precision CPU reference by 291.76\,mm at trajectory P95. We traced the error to discarded contact witnesses and coordinate-sensitive collision arithmetic, repaired both, and tested the result through seam crossing, braking, and independent resets. On one RTX 5090 Laptop GPU, RILLE advanced 4,096 independent rover worlds at 49.14\,ms batch P95, meeting a 20\,Hz control deadline. It delivered 94,538 control transitions/s, \(3.15\times\) the matched threaded CPU baseline, with equivalent host-delivered state. At 12,288 worlds, RILLE sustained 2.35 million aggregate world physics ticks/s. Generating stereo rays on the GPU also increased valid stereo-pair delivery by 40\% at fixed resolution and cadence. A separate Chang'e-4 reconstruction uses orbital imagery and Yutu-2 stereo to check local depth and shadows. Two rovers each traversed 10\,m in the shared reconstructed scene with synchronized contact and inertial telemetry. RILLE provides an authored terrain fixture, editable rover models, and benchmark tooling so researchers can reproduce the comparison and test their own rover configurations.
\end{abstract}

\begin{small}
\end{small}

\section{Introduction}
A plausible rendering can conceal a physically wrong contact, and a deterministic simulation can conceal it more efficiently. Consider a rover approaching a terrain seam. A solver can reproduce the same sequence of outputs on every repeat while selecting different contact witnesses from a reference. That divergence can change subsequent braking and the data used for policy evaluation. The vulnerable unit is the trajectory of each rover. Whole-batch agreement, mean error, and raw step rate can all miss the failure.

On the lunar surface, the same problem extends beyond physics. Navigation experiments also depend on camera pose, local relief, illumination, sensor clocks, and the origin of the evidence used for scoring. An orbital surface gives regional context. Rover stereo supports finer features along specific viewpoints. Inferred sides, occlusion completion, and synthetic fill can change results even when the model looks convincing. We need a workflow that exposes those assumptions and still runs at useful scale.

RILLE (\emph{Reproducible Illumination and Locomotion in Lunar Environments}) connects these questions through three testable contributions.

\begin{enumerate}
\item \textbf{A contact failure and a causal intervention.} We trace divergent wheel--heightfield contacts using the same integration state, identify the loss of valid witnesses and a late coordinate-sensitive penetration, then test a combined repair at fixed geometry, integration step, and force law.
\item \textbf{A qualified operating envelope on one workstation.} We compare stock CPU and repaired CUDA with identical host outputs, enforce trajectory, replay, and reset gates, and measure the crossover, usable control deadline, peak sustained throughput, and allocation limit as separate outcomes.
\item \textbf{A bridge from real source products to reproducible experiments.} We carry the ancestry of Chang'e-4 terrain and observations into local depth and shadow tests, record synchronized native dynamics and telemetry, and release an authored companion with a simpler data and integration boundary.
\end{enumerate}

This structure separates two hypotheses. First, preserving the intended contacts and conditioning their arithmetic recovers agreement on the studied wheel--heightfield route. Second, a batched CUDA implementation can outperform threaded CPU at a common observation boundary while satisfying that agreement. A different rover, terrain, contact law, sensor workload, or machine can move the resulting envelope. The native Atlas experiments make that distinction useful because their telemetry and rendering load can be measured separately from the portable state benchmark.

\section{Related work}
\textbf{Planetary robotics and simulation.}
OmniLRS combines GPU physics and RTX rendering with procedural refinement and evaluates rock recognition against Apollo imagery~\citep{omnilrs}. MARE publishes shadow classes, time-stamped stereo, lidar, event and single-photon observations, and labeled training data~\citep{mare}. NASA VIPER RSIM addresses operations and integrates mission-specific terrain, wheel, camera, and illumination models~\citep{viper}. The NASA/JHU APL Lunar Autonomy Challenge uses a shared IPEx digital twin for exploration and mapping~\citep{nasaLAC}. Space Robotics Bench provides scalable, randomized planetary tasks, including excavation and robot learning~\citep{spacebench}. Sim2Dust evaluates real transfer to a wheeled rover on granular lunar-analogue terrain~\citep{sim2dust}. These are complementary capabilities and stronger controls for their respective labeled sensing, mission qualification, or physical transfer questions.

\textbf{Simulation performance and credibility.}
MuJoCo supplies the CPU reference and MuJoCo Warp the pinned CUDA starting point~\citep{mujoco,mjwarp}. mjlab packages GPU robot learning around the same physics family, while Isaac Lab and Newton provide alternative GPU tooling and integration boundaries~\citep{mjlab,isaaclab,newton}. GPUSimBench studies physical alignment, repeatability, and throughput across multiple solvers and tasks~\citep{gpusimbench}. Here we use a narrower rover workload to localize the failing wheel--terrain computation and establish a controlled performance comparison after repair. Published step counts from other workloads remain in their authors' units.

\textbf{Orbital, ground, and celestial evidence.}
Chang'e-4 mission mapping already combines original orbital, descent, and rover observations~\citep{di2019,wu2021}. Lunar-CV pairs actual orbital orthophotos with synthetic rover panoramas~\citep{lunarCV}. ESA Lunar X-view generates corresponding overhead maps and ground panoramas with PANGU~\citep{xview}. PANGU supports star catalogs and sensor point-spread functions, and SurRender provides mission-oriented optical simulation~\citep{pangu,surr}. NASA POLAR and SPICE-HL3 offer independently instrumented analog observations for physical sensing tests~\citep{polar,spice}. RILLE's contribution is the executable link between source-tracked scene variants, supported rover-view checks, synchronized observations, and measured dynamics quality. It uses established image and celestial modeling ideas in a different experimental workflow.

\section{Portable experiment}
\subsection{Frozen geometry and output contract}
The portable fixture contains a four-wheel skid-steer rover on two authored terrain tiles with a shared edge and local relief. The rover starts from the same lunar-gravity state at \(1.62\,\mathrm{m\,s^{-2}}\). Both backends use the same height samples, cell diagonals, physical settings, commands, and initial states. The solver tick is 2.5\,ms. A policy interval consumes 20 solver ticks at 20\,Hz. The 310-window scripted route settles for 30 windows, drives for 240, and brakes for 40. It draws no random actions.

MuJoCo Core 4.0.1 runs the double-precision CPU reference. The CUDA arm uses single precision on a pinned development revision of MuJoCo Warp 4.0.1 and Warp 1.15.0. A graph advances one full policy interval. The model is shared across independent worlds, which retain separate controls, clocks, episode state, and buffers. At the matched boundary both backends synchronize and materialize packed float32 position and velocity on the host. A separate resident arm synchronizes with those values on the device. Compilation, process setup, image capture, file export, and learning are outside the matched state interval.

A \emph{transition} advances one world by one control interval and makes the requested state available to its consumer. Thus a valid host rate \(R\) corresponds to \(20R\) individual world physics ticks/s. A \emph{batch latency} covers the entire eligible batch and uses the same output boundary as the rate. With batch size \(N\) and elapsed times \(t_j\) for \(B\) completed policy intervals, the reported throughput is
\[
R_{\mathrm{host}}=\frac{NB}{\sum_{j=1}^{B}t_j}.
\]
We report per-window P50 and P95 separately. The timing unit, work definition, and eligibility requirements matter when comparing a different rendering or learning pipeline.

\subsection{Reference and replay gates}
Evaluate position over the full route. Let \(i\) index a world and \(k\) a policy boundary. The per-world reference and CUDA positions are \(\mathbf p_{i,k}\) and \(\hat{\mathbf p}_{i,k}\). Our gate is
\[
e_{95}=\max_{i} Q_{0.95,k}\!\left(\|\hat{\mathbf p}_{i,k}-\mathbf p_{i,k}\|_2\right).
\]
Taking the time percentile within each lane ensures a minority of failing lanes cannot disappear in a pooled statistic. We require \(e_{95}\leq 30\) mm, worst endpoint discrepancy \(\leq 35\) mm, terminal speed below 30\,mm/s, seam traversal, finite in-bounds state, and zero buffer overflow. These are operational tolerances against the simulator reference. We report the historical upstream trajectory statistic in its original receipt form.

A repeated GPU graph and fresh allocation must reproduce the eligible state bitwise on the tested configuration. At initial sizes we also compare eager and graph execution and hold state and controls fixed while changing batch composition. Mixed episodes stagger starts and issue independent action changes, delayed starts, and selective resets. Each role is compared with a separate solo execution of that role. Checks cover world time, commands, and state. This distinguishes a real isolated reset from a reset that restores pose while leaving stale episode state.

\subsection{Localize contact divergence before testing scale}
We inject the same float32-representable integration state into the compared implementations and record the candidate prism, points, depths, normals, constraints, and impulse. Two distinct interventions separate selection from geometric arithmetic.

\begin{enumerate}
\item \textbf{Retain distinct prism witnesses.} The pinned CUDA reduction can retain a smaller contact set even when the CPU witnesses are almost coincident. At tick 3,692, two CPU points were 9.63\,$\mu$m apart. Suppressing either reduced 12 constraint rows to eight and changed peak generalized constraint force by 1.85--1.87 in engine generalized-force units, close to the measured CPU--CUDA difference of 1.86. We replay the reduction rule on CPU-generated candidates across the whole route to test whether selection alone explains the divergence.
\item \textbf{Condition the narrow phase in local coordinates.} Retention alone still produced a late failure at tick 5,173. For the same integration state and terrain prism, the Warp CPU diagnostic gave 279.85\,mm penetration and a downward normal. The stock CPU calculation gave 17.62\,$\mu$m. Injecting the CPU manifold in its original order into Warp CPU brought solved acceleration within \(4.0\times10^{-5}\) in the engine's generalized coordinates. We subtract the moving geometry's origin during convex collision arithmetic and transform the returned witnesses back to world coordinates.
\end{enumerate}

The combined intervention preserves the original geometry, diagonals, time step, and force law. The localization diagnostic runs in Warp CPU to isolate the computation, while route qualification uses repaired CUDA. We claim agreement for the combined change on the tested route. The experiment does not estimate the isolated benefit of applying recentering on every terrain or articulation.

\subsection{Timing, hardware, and admission}
The matched runs reuse a warm checkpoint at control window 175. A separate full route supplies validity, including the braking and seam portions, and a separate set of mixed episodes checks resets. Each headline paired point includes at least 60\,s of timed work per backend. Timing uses a Core Ultra 9 285HX with 24 logical CPUs, RTX 5090 Laptop GPU with 24,463\,MiB reported memory and a configured 150\,W ceiling, 63.4\,GiB host RAM, and Windows Balanced with NVIDIA driver 610.74. The CPU run uses 24 workers. Paired measurement requires the expected device, idle-device admission, and guarded memory and thermal limits. Host system commit, sampled VRAM, sampled device utilization, and device work and copy timing are separate signals. A guard stop preserves its reason and receives no throughput value.

\section{Contact validity and qualified performance}
\subsection{A deterministic route can fail the reference comparison}
The deterministic upstream eight-world route yielded 291.76\,mm trajectory P95 and 72.56\,mm worst endpoint error. Applying the same candidate subset rule to the native CPU contacts gave 17.09\,mm trajectory P95 and 12.73\,mm endpoint error over the full route. The reduction thus explains the local force and constraint discrepancy while leaving the much larger route error unexplained. The same-state late witness identifies an additional mechanism before the constraint solver.

With retention and recentering, the CUDA route passed at 1, 4, and 8 worlds and the retained larger counts. At 4,096 worlds, worst-lane P95 was 9.30\,mm, worst endpoint error was 7.59\,mm, and terminal speed was 12.15\,mm/s. Constraint demand peaked at 76 rows/world without overflow. Mixed episode roles matched their solo traces. A separate frozen-control experiment at 512 worlds used simulated wheel and inertial observations and also passed the solo/mixed and replay checks. The active controller case checks causal observation plumbing and has no learning score.

\begin{table}[htbp]
\centering
\caption{Mechanism and qualification evidence. Route metrics summarize complete drives, while the last two entries measure one terrain prism at the same state and tick.}
\label{tab:contact}
\begin{tabularx}{\linewidth}{@{}Yrr@{}}
\toprule
Variant or diagnostic & Trajectory P95 / penetration & Worst endpoint\\
\midrule
Deterministic original GPU, 8 worlds & 291.76\,mm & 72.56\,mm\\
CPU contact subset replay & 17.09\,mm & 12.73\,mm\\
Combined repaired CUDA, 4,096 worlds & 9.30\,mm & 7.59\,mm\\
Stock CPU contact, tick 5,173 & 17.62\,$\mu$m & ---\\
Retention-only Warp CPU, same witness & 279.85\,mm & ---\\
\bottomrule
\end{tabularx}
\end{table}

\subsection{The fastest batch and the usable control batch differ}
At 256 worlds, threaded CPU delivers 27,534 valid transitions/s versus 7,049 on CUDA, a \(3.91\times\) advantage for CPU. The first retained matched CUDA win occurs at 1,024 worlds, at 32,553 versus 28,443. At 4,096 worlds, CUDA reaches 94,538 versus 30,045, a \(3.15\times\) gain, with 49.14\,ms P95 versus 158.95\,ms on CPU. The nearest higher CUDA point at 4,352 still passes correctness with a 57.05\,ms P95 and hence misses the 20\,Hz tail deadline. The separate CPU bracket reached a largest retained pass of 1,120 worlds, with some run-to-run deadline variation around that boundary.

At 12,288 worlds, 60.18\,s of measured work yields 117,627 host transitions/s or approximately 2.35 million individual world physics ticks/s. The largest qualified count is 17,920, where throughput decreases to 107,468 transitions/s and batch P95 increases to 194.59\,ms. The 18,432-world candidate reached the Windows system-commit reserve three times before qualifying. At 4,096 worlds, median device work and copy were 43.33 and 0.095\,ms. At 12,288 they were 103.99 and 0.142\,ms. The peak point used approximately 99\% median active GPU utilization and 12.36\,GiB peak device memory including background allocation. The largest qualified batch used 18.98\,GiB. These timings indicate a predominantly device-side bottleneck at those two packed-state boundaries. Camera transfers, reset cadence, or allocating more scenes can move the bottleneck.

\begin{figure}[htbp]
\centering
\includegraphics[width=\linewidth]{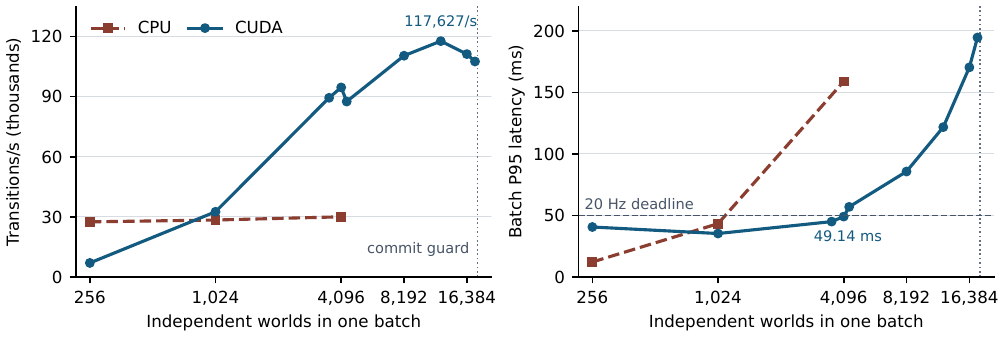}
\caption{Qualified state-only timing. Matched CPU/CUDA comparisons use the same route, machine, and host state fields at 256, 1,024, and 4,096 worlds. Additional CUDA points measure the 50\,ms tail deadline, peak throughput, and capacity. The 8,192-world screen takes 28.51\,s. Other plotted timing points each include at least 60\,s. The system-commit guard receives no throughput credit.}
\label{fig:scaling}
\end{figure}

\begin{table}[htbp]
\centering
\caption{Operating points for synchronized float32 host state. The 4,352 point passes physics qualification and misses the wall-time deadline.}
\label{tab:scale}
\begin{tabularx}{\linewidth}{@{}lrrrY@{}}
\toprule
Backend & Worlds & Transitions/s & P95 (ms) & Interpretation\\
\midrule
CPU & 256 & 27,534 & 12.26 & CPU favored\\
CUDA & 256 & 7,049 & 40.68 & CUDA fixed cost dominates\\
CPU & 1,024 & 28,443 & 43.37 & Matched count\\
CUDA & 1,024 & 32,553 & 35.38 & Retained crossover bracket\\
CPU & 4,096 & 30,045 & 158.95 & Matched count\\
CUDA & 4,096 & 94,538 & 49.14 & Largest verified CUDA deadline pass\\
CUDA & 4,352 & 87,501 & 57.05 & Deadline neighbor\\
CUDA & 12,288 & 117,627 & 121.83 & Sustained throughput peak\\
CUDA & 17,920 & 107,468 & 194.59 & Largest qualified tested batch\\
CUDA & 18,432 & --- & --- & Host system-commit guard\\
\bottomrule
\end{tabularx}
\end{table}

\subsection{Stereo and image delivery have distinct costs}
The fixed sensor workload uses portable CPU physics, CUDA ray processing, 96-by-60 pixels per eye, 5\,Hz stereo, and 20\,Hz IMU. At 160 worlds, staging the full camera ray bundle on the host gives 1,641 valid pairs/s and 45.23\,ms P95. Uploading compact eye poses and generating rays on the device gives 2,297 pairs/s and 29.24\,ms P95. The measured gain is \(1.40\times\) with identical delivery fields, matching first-capture timing, and zero drops in the retained runs. At 256 worlds the sensor checks still pass, while 60.34\,ms P95 exceeds the 20\,Hz deadline.

In a separate direct-light test the backend renders two fixed 192-by-120 authored views per warm batch. Across seven repeats on the Windows workstation, Warp CPU delivers 28.41 images/s and CUDA 1,306.51 images/s including synchronization and readback, a \(46.0\times\) gain. RGB, visibility, and terrain-validity masks agree exactly on the checked views. P95 optical-depth difference is 0.48\,$\mu$m on common valid pixels. The companion also tested a frozen-atlas prepared trace, where 192 paired CPU/CUDA cases consumed 4.818 and 0.741\,s of tracing, respectively. The Atlas end-to-end pilot includes geometry loading and processing. We keep state rollout, stereo and direct-light timings in their own units and expose what was delivered to the consumer.

\section{Flight-grounded scene and native replay}
\subsection{Ancestry, geometry, and observable support}
Atlas-039 retains a detailed ground surface and a 5\,m orbital-control surface in a declared local east--north--up frame. The reconstruction uses source-tagged orbital context and rover-image-derived detail in the Chang'e-4 landing region. The LROC landing-site collection includes orthophotos at 1.4 and 5\,m/pixel~\citep{lroc}, and a separate mission mosaic reports 0.9\,m/pixel~\citep{di2019}. These rates describe the products, while the computational ground grid has 5\,cm spacing. Atlas-039 contains 441 tiles, 7,056 windows, and 840 verified shared edges. Its 95 flight-derived rock shape prototypes are distinct from inferred placement and occlusion closure. The detailed tagged samples contain approximately 69.70\% inherited rover-image reconstruction, 30.26\% native-grid fill, and 0.04\% coarse-grid fill. The count of independently qualified ground cells at 5\,cm absolute accuracy is zero.

We distinguish optical depth from map height. For a rectified camera pair with focal length \(f_x\) in pixels, baseline \(B\), and disparity \(d\), optical depth follows \(Z=f_x B/d\). The axes, camera calibration, exposure pose, and valid footprint define which rays can be compared. In held-view measurements we process the flight pair and rendered pair with the same pinned reciprocal SGBM procedure. Report a depth error jointly with its supported and candidate ray counts. Nearby rays are correlated and support changes with texture and shadows. Two plausible map ties for the June case lie 8.43\,m apart despite good local image registration, so the local receiver frame and absolute horizontal registration need separate gates.

\subsection{Local geometry and the opposite-Sun test}
At Q051, the compact rock model gives 28.82\,mm P95 flight-to-render stereo-depth difference on 166 of 400 fixed candidate rays. At Q018, the frozen crater gives 1.440\,m P95 on 45,801 of 158,964 eligible rays. An exact alternate-exposure surface gives 1.253\,m P95 with a different valid footprint. Differences in the scene, support mask, and sensitivity to registration prevent imaging fit from serving as a global elevation certificate.

The direct renderer samples the finite solar disk and marks visibility along each direction. The corresponding background, material, and exposure settings are part of the record. The plane-normal and far-occluder geometry determine the expected shadow, while a native RTX configuration can include reflected paths. We compare the same frozen receiver support before and after an inferred rock closure. Balanced accuracy is
\[
\operatorname{BA}=\tfrac12\left(\operatorname{TPR}_{\mathrm{shadow}}+
                                \operatorname{TPR}_{\mathrm{lit}}\right).
\]
At Q032, closure improves BA from 87.15\% to 95.34\%. Under the opposite Sun at C055 it falls from 85.33\% to 75.29\%. Body stereo from C055 contributed to the model and the held quantity in that case is shadow agreement. The reversal illustrates a specific scientific use for this workflow. Surface completion decisions can help a particular illumination condition and harm another before they enter a perception or navigation benchmark.

\begin{table}[htbp]
\centering
\caption{Evidence grades for Atlas-039. The units, target, and support define each result.}
\label{tab:atlas}
\begin{tabularx}{\linewidth}{@{}p{0.22\linewidth}YY@{}}
\toprule
Check & Measured evidence & Scope\\
\midrule
Atlas structure & 441 tiles, 7,056 windows, 840 edges and 5\,cm posting & Asset continuity and provenance\\
Rock depth Q051 & 28.82\,mm P95 on 166/400 rays & Local flight-to-render stereo, compact shape\\
Crater depth Q018 & 1.440\,m P95 on 45,801/158,964 rays & Local flight-to-render stereo, frozen ground\\
Closure Q032 & 87.15\% to 95.34\% balanced shadow accuracy & Same receiver and Sun before and after closure\\
Closure C055 & 85.33\% to 75.29\% balanced shadow accuracy & Opposite-Sun shadow and same support within the case\\
\bottomrule
\end{tabularx}
\end{table}

\subsection{Separate motion, telemetry, and rendering}
Two native rover articulations share a resident Atlas scene in GPU PhysX at 400\,Hz. Their 66.4\,s drive advances 10.0242 and 10.0246\,m. Both move in 1,250 of 1,328 control windows. The contact audit accounts for 469.26\,s of 677.51\,s control wall time and native world steps account for 131.34\,s. The accounting exposes the benefit of batching audit readback and the possible limits of increasing accelerator occupancy. A separate native readback experiment retained 2,140 control windows and 214 stereo pairs while dropping control wall time from 503.6 to 458.4\,s.

Normal impulse over the policy interval divided by 50\,ms supplies average per-wheel normal load. We record mount-frame specific force and angular rate, their acquisition and delivery clocks, and the effective time of the render pose. These signals describe the simulated contact and sensor models. A separate external-view replay accepts the stored poses and runs RTX at \(1{,}920\times 1{,}080\), delivering all 288 expected samples with exact applied pose matrix readback. The native dual-onboard capture has its own short-run qualification. The tested hardware and scene yield four independent native replicas under a separate resource-bracket experiment. Coexisting actors, independent replicas, and independently resettable portable worlds measure different forms of scale.

\begin{table}[htbp]
\centering
\caption{Two coexisting native rovers sharing the Atlas scene. These measurements describe one native run.}
\label{tab:native}
\begin{tabularx}{0.88\linewidth}{@{}Yrr@{}}
\toprule
Quantity & Rover 1 & Rover 2\\
\midrule
Forward travel (m) & 10.0242 & 10.0246\\
Maximum cross-track deviation (cm) & 4.64 & 1.85\\
Terminal speed (mm/s) & 4.72 & 1.72\\
Synthesized IMU samples & 13,280 & 13,280\\
Audited contact ticks including settle & 27,360 & 27,360\\
\bottomrule
\end{tabularx}
\end{table}

A separate portable CUDA experiment uses an Atlas-derived heightfield at 200\,Hz in two independent worlds. It advances 2,522.5 simulated seconds in 312.96\,s of measured physics and telemetry as the two vehicles complete 45 waypoint stops each, reaching 200.064 and 200.016\,m. A separate replay produces synchronized rover and sensing views. This establishes a portable long-drive and rendering workflow. Physical interactions between vehicles require the native shared scene.

\subsection{Celestial measurements and availability}
The authored companion can reproduce a sealed synthetic sky. One stationary tracker fixture matched 10 stars with 1.62\,arcsec attitude error. An archived flat-seam replay applied two image-derived attitude updates and zero horizontal fixes. The wheel-quiet gate in a separate driven recording refused all 106 delivered tracker opportunities. These are checks of a sensor and its decision rule. Mission use requires a separate optical calibration, availability analysis under obstructions and motion, and an independent source of position.

\section{What the benchmark enables}
\subsection{Choose the right performance boundary}
A mission team can use a fast batch to screen wheel configurations, control gains, or policy robustness across independent perturbations. The 20\,Hz tail-qualified point is appropriate when an interactive controller depends on timely complete state. Offline state collection can use the separately measured throughput peak. Sensor design and hardware-in-the-loop workloads should choose a sensor delivery boundary and keep the observation age within the controller's contract. Table~\ref{tab:comparison} explains why those decisions differ across common peers.

\begin{table}[htbp]
\centering
\caption{Interpretation of the external comparisons. A numerical speed ranking requires the same plant, controls, outputs, validity gates, and machine.}
\label{tab:comparison}
\begin{tabularx}{\linewidth}{@{}>{\raggedright\arraybackslash}p{0.24\linewidth}YY@{}}
\toprule
Comparison & Strong evidence from the comparator & Direct question to compare next\\
\midrule
Stock MuJoCo / pinned MJWarp & Measured reference and unmodified contact control on the same fixture & Repeat the pair across a held-out rover and seam geometry\\
OmniLRS / MARE & GPU terrain and rendering, photometric transfer and broad labeled sensor outputs & Use one route and Sun, pin the delivered camera channels, and report error and valid coverage with throughput\\
Space Robotics Bench / mjlab & Open, vectorized robot learning and parallel planetary tasks & Port the same plant, clocks and state boundary to isolate frontend and solver throughput\\
Sim2Dust / NASA VIPER RSIM & Physical analogue transfer and mission-system proving ground evidence & Compare under common wheel/soil and sensor calibration with independent held truth\\
Lunar-CV / Lunar X-view / PANGU & Cross-view terrain and sky primitives and published imaging datasets & Use the same map, field of view, Sun, and admissible support for an image or localization task\\
\bottomrule
\end{tabularx}
\end{table}

The published throughput context is workload-specific. Space Robotics Bench reported over 100,000 environment steps/s for lightweight landing at 1,024 environments and around 15,000 for most locomotion or manipulation tasks at 512 on an RTX 4090 desktop with randomized inputs~\citep{spacebench}. MARE reported 0.79 mean intersection-over-union for low-Sun shadow prediction against its own rendered masks~\citep{mare}. These figures preserve their authors' step units and references. The equivalent comparison for RILLE uses matched rover physics and host state or identical optical geometry and delivered image fields, with one error and support protocol for both.

For a fixed budget \(M\) of transitions, \(T_\mathrm{collect}=M/R\). The matched 4,096-world rates project 100 million transitions to 55.47 min on CPU and 17.63 min on CUDA. They are extrapolations from the retained measurement windows. If baseline collection occupies fraction \(f\) of a sequential experiment and improves by \(S\), the fixed-work wall-time sensitivity is \(1/((1-f)+f/S)\). For \(f=0.75\) and the matched ratio, it is \(2.05\times\). Learning, observation refresh, logging, and reset schedules can change both \(f\) and sample needs. Time to a held score requires a measured learner under a fixed task, policy and observation contract.

\subsection{Applications or claims a user can test}
\textbf{Terrain and working-site selection.} Audit which orbital or ground observations support a route. Perturb slope, roughness, station offsets, and view support independently. Use repeatable deployment stressors to reject sensitive route families early, then use surveyed or flight data to address actual-site hazards.

\textbf{Low-light perception and reference navigation.} Place the same calibrated stereo cameras under changed Sun settings. Plot depth error only on joint validity and report the coverage lost under harsh lighting. Route observations preserve capture and delivery times. A detached scorer can compare estimators without leaking scene truth, and explicit refusal events let authors evaluate the tradeoff between availability and false fixes.

\textbf{Rover design and control.} Change mass, wheel geometry, control settings, or sensor mounts in a portable profile, then run an authored seam and brake. Keep the geometry and actor provenance with the saved state. A solver change, different time step, or output-boundary change triggers its own route qualification and timing.

\textbf{Operational rehearsal and mission design.} Record a native drive once and render the same trajectory for different inspection views. Separate recorded replay from a fresh control run when changing actions or vehicle dynamics. Applications on unknown terrain depend on geometry, traction, illumination, and sensor uncertainty. A reproducible procedure to screen hypotheses narrows the work before deployment and makes external hardware tests easier to target.

\subsection{Comparative and physical limitations}
The throughput claim covers one authored rover, heightfield and machine, with tested episode patterns and solver versions. Its reference is simulator-relative. A model of deformable regolith, dust, wheel sinkage, or optical calibration needs separate physical evidence. The flight-view results are local, uncertain where visibility fails, and affected by the placement of occluding geometry. Native control rate is sensitive to resident tiles and contact auditing. GPU memory headroom and Windows system commit are separate constraints. The scope also differs from a public simulator ranking, where particle excavation, sensors, wall-clock boundaries, policies and hardware vary across published benchmarks.

The next causal replication should freeze additional wheel sizes, terrain slopes, roughness, and seam families before running the original, retention-only, recentering-only, and combined variants. Record contact onset, local directions and forces with the same state and line-of-action conventions. A translation test controls the world coordinates while retaining relative geometry. Repeat paired timings on another host and retain the first reason a larger batch fails. For mission-level claims, replay under fixed exposure and cadence, hold out routes and use an independent physical reference for traction, localization or sensing.

\section{Code, data, and reproducibility}
The \href{https://github.com/leoask2002/RILLE}{public RILLE repository} provides authored terrain, original synthetic camera examples, three configurable rover profiles, dependency locks, CPU/CUDA benchmark instructions, and the contact patch against the specified MuJoCo Warp pin. The benchmark tables and units accompany the software in the \href{https://github.com/leoask2002/RILLE/tree/dee1724084bebaa57b39bf7c33625b955ab5e867/benchmarks}{pinned benchmark snapshot}. The standard-library scene and fixture replay provide a lightweight entry point. The MuJoCo, OpenUSD, and optional CUDA workflows are separately documented with tested versions. We provide original redistribution-cleared authored visualizations, including a rover replay clip and comparable host-delivery plots. A reproduction starts with the documented platform preflight and replay checks, then records the exact commit, route hash, backend, device and limits before collecting timings.

\begin{figure}[htbp]
\centering
\includegraphics[width=0.89\linewidth]{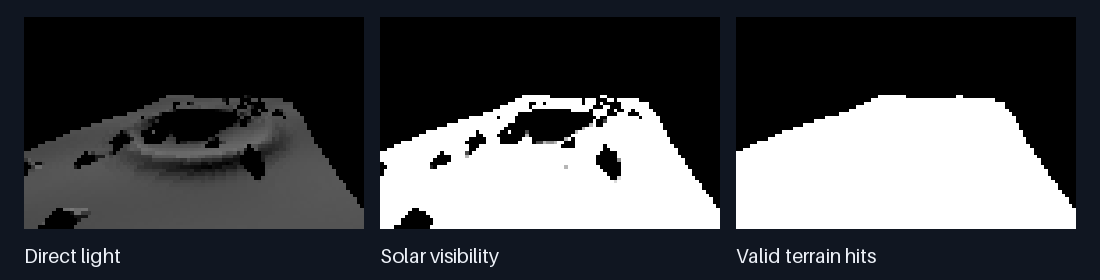}
\caption{The public authored scene produces direct light, finite-Sun visibility and camera validity with a sealed configuration. This illustration uses original authored assets.}
\label{fig:authored-light}
\end{figure}

\begin{figure}[htbp]
\centering
\includegraphics[width=0.91\linewidth]{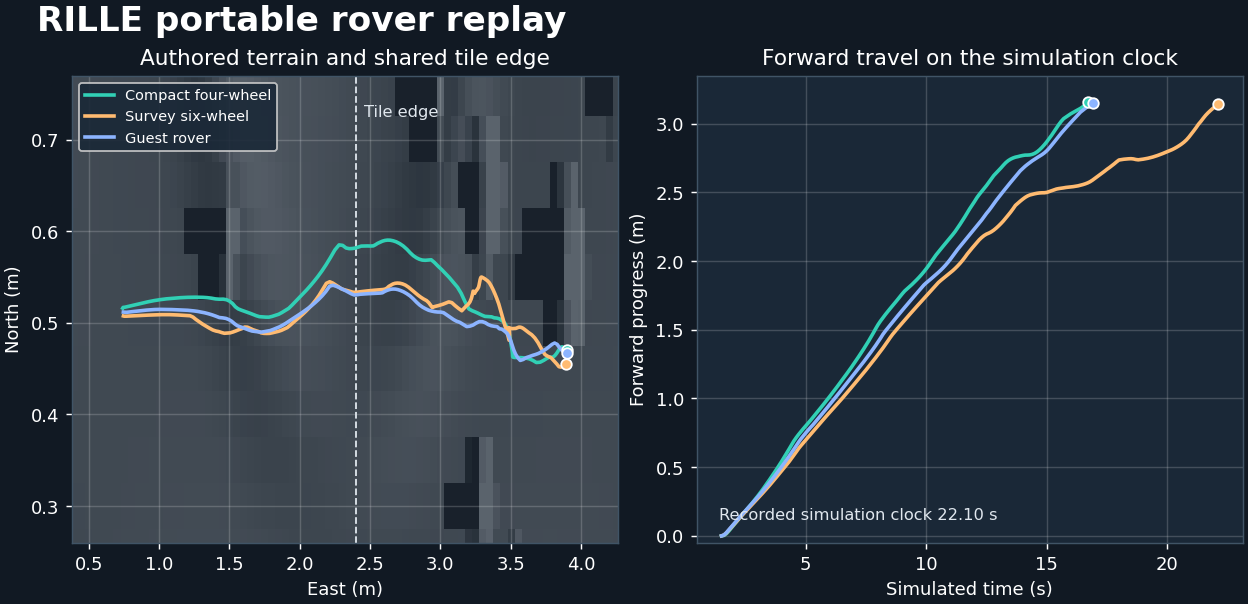}
\caption{The public gallery replays three separately qualified compact, six-wheel and configurable guest drives. At left the dashed line marks the shared edge of the two authored tiles. At right, logged forward progress shows each drive along its own simulation clock.}
\label{fig:authored-rovers}
\end{figure}

Atlas-039 experiments preserve input geometry identifiers, ancestry, registered observations, and expected measurements in a controlled project archive. The source-product identifiers and evidence scopes in this article help researchers design comparable work. Original mission imagery, restricted terrain derivatives, unredacted drive observations, and detached reference poses are handled under their source and project terms. The public authored example independently reproduces the software workflow and benchmark contract.

\section{Conclusion}
Simulation earns its speed when each accepted transition preserves the robot and observation semantics that an experiment depends on. RILLE demonstrates a deterministic wrong contact, a measured local repair, and a qualified throughput, deadline, and capacity envelope on the same machine. It places those numbers beside a provenance-tracked lunar scene whose flight-view and native-motion evidence can also be falsified. This gives rover researchers a practical starting point for testing new controllers, sensors, routes and designs, with explicit evidence boundaries as they take the work into less familiar terrain.

\end{document}